\documentclass[letterpaper]{article} % DO NOT CHANGE THIS
\usepackage[preprint]{aaai2027}  % DO NOT CHANGE THIS
\usepackage[hyphens]{url}  % DO NOT CHANGE THIS
\usepackage{graphicx} % DO NOT CHANGE THIS
\usepackage{natbib}  % DO NOT CHANGE THIS AND DO NOT ADD ANY OPTIONS TO IT
\usepackage{caption} % DO NOT CHANGE THIS AND DO NOT ADD ANY OPTIONS TO IT
\usepackage{booktabs}
\usepackage{amsmath}
\usepackage{amssymb}
\usepackage{tikz}
\usetikzlibrary{arrows.meta,positioning,fit,backgrounds,calc}
\newcommand{\RetMEbase}{38.4}
\newcommand{\RetMElarge}{59.6}
\newcommand{\RetBge}{64.2}

\newcommand{\BgeRom}{0.4271}

\newcommand{\RetEngBge}{85.7}
\newcommand{\BmNat}{0.3197}
\newcommand{\BmRom}{0.0069}
\newcommand{\NineOfNine}{9}
\newcommand{\NineMaxP}{1.7\times 10^{-3}}

\newcommand{\EngRomD}{+0.1426}
\newcommand{\EngRomLo}{+0.1118}
\newcommand{\EngRomHi}{+0.1741}
\newcommand{\EngRomP}{4.4\times 10^{-17}}

\newcommand{\LexNat}{78.0}
\newcommand{\NliNat}{95.7}

\newcommand{\AbstNat}{6.2}

\newcommand{\AbstRom}{28.3}

\newcommand{\PairN}{287}

\newcommand{\DCorrAbs}{21.6}
\newcommand{\DCorrP}{1.8\times 10^{-11}}
\newcommand{\DLexPp}{-1.0}
\newcommand{\DLexAbs}{1.0}
\newcommand{\DLexP}{8.2\times 10^{-1}}

\newcommand{\DNliAbs}{4.2}
\newcommand{\DNliP}{1.7\times 10^{-2}}

\newcommand{\DNliXAbs}{6.6}
\newcommand{\DNliXP}{2.3\times 10^{-2}}

\newcommand{\DSilLexAbs}{18.5}

\newcommand{\DSilNliAbs}{16.7}

\newcommand{\DSilNliXAbs}{2.8}

\newcommand{\RhoMde}{5.2}
\newcommand{\RhoXlm}{3.3}

\newcommand{\UCorrPp}{+24.0}

\newcommand{\UCorrP}{1.9\times 10^{-19}}

\newcommand{\ULexPp}{+17.1}

\newcommand{\ULexP}{4.8\times 10^{-8}}

\newcommand{\USilPp}{-3.6}

\newcommand{\USilP}{2.6\times 10^{-1}}
\newcommand{\UncondN}{421}
\newcommand{\RhoMdeLo}{2.8}
\newcommand{\RhoMdeHi}{17.9}
\newcommand{\RhoXlmLo}{1.7}
\newcommand{\RhoXlmHi}{15.1}
\newcommand{\RhoLoMin}{1.7}
\newcommand{\WrN}{180}
\newcommand{\WrCorrNat}{72.2}
\newcommand{\WrCorrRom}{58.3}

\newcommand{\WrCorrAbs}{13.9}
\newcommand{\WrCorrP}{4.7\times 10^{-4}}

\newcommand{\RmN}{79}
\newcommand{\RmCorrNat}{77.2}
\newcommand{\RmCorrRom}{58.2}

\newcommand{\RmCorrAbs}{19.0}
\newcommand{\RmCorrP}{1.5\times 10^{-3}}
\newcommand{\RmCorrLo}{+8.9}
\newcommand{\RmCorrHi}{+29.1}

\newcommand{\RmLexPp}{+1.3}

\newcommand{\RmLexLo}{-10.1}
\newcommand{\RmLexHi}{+11.4}
\newcommand{\ChunkChars}{900}
\newcommand{\ChunkOverlap}{150}
\newcommand{\TopK}{5}
\newcommand{\Distractors}{50{,}000}
\newcommand{\TokenBudget}{2{,}400}
\newcommand{\CorpusTa}{886}
\newcommand{\CorpusTe}{1{,}107}
\newcommand{\CorpusHi}{1{,}007}
\newcommand{\NatPresCorr}{68.5}
\newcommand{\NatPresLex}{79.9}
\newcommand{\NatAbsCorr}{2.3}
\newcommand{\NatAbsLex}{71.3}
\newcommand{\BlindRatio}{30}
\newcommand{\AinCNat}{75.1}
\newcommand{\AinCRom}{49.9}

\newcommand{\RrfBest}{0.5089}
\newcommand{\RrfShare}{34.4}
\newcommand{\LlmEng}{0.4755}
\newcommand{\LlmEngShare}{20.3}
\newcommand{\LlmNat}{0.2018}
\newcommand{\XlitSel}{0.3849}
\newcommand{\XlitNaive}{0.0895}
\newcommand{\RrfVsRomD}{+0.0818}
\newcommand{\RrfVsRomP}{1.2\times 10^{-10}}
\newcommand{\LlmVsRomD}{+0.0484}
\newcommand{\LlmVsRomP}{2.1\times 10^{-3}}
\newcommand{\CerEquivRom}{0.159}
\newcommand{\XlitCerRom}{0.96}

\newcommand{\XlitCerHi}{0.74}
\newcommand{\CerNinety}{0.042}
\newcommand{\CerEighty}{0.093}
\newcommand{\ValChecked}{421}
\newcommand{\ValAgree}{96.4}
\newcommand{\ValErr}{3.6}
\newcommand{\ValChanged}{15}
\newcommand{\GapVone}{0.2404}
\newcommand{\GapVtwo}{0.2379}
\newcommand{\GapShift}{0.0025}

\newcommand{\EngTokLo}{38}
\newcommand{\EngTokHi}{44}
\newcommand{\EngTokAll}{41}
\newcommand{\EngTokMinLen}{3}

\title{Faithful but Wrong: Romanized Code-Mixed Queries Break Retrieval\\
While Faithfulness Metrics Barely Move}

\author{Srinivasa Sai Chava}
\affiliations{Boston University}

\begin{document}
\maketitle

\begin{abstract}
Hundreds of millions of people type their own languages in Latin script, mixing in
English as they go. We ask what this does to retrieval-augmented generation, and
find a failure that the faithfulness half of the standard monitoring stack
barely registers on the answers it checks. On a
\ValChecked-query testbed in Tamil, Telugu and Hindi whose romanized forms are
\emph{fully} human-validated, romanizing a query costs more than asking it in a
different language altogether: against the strongest retriever tested, English
queries beat romanized ones by $\EngRomD$ nDCG@10 ($p = \EngRomP$), and the pattern
holds in all \NineOfNine{} language-by-encoder cells. The damage reaches the
answer---correctness falls \DCorrAbs~pp---but the metrics a production system
watches barely move. Lexical groundedness does not change at all
($\DLexPp$~pp, $p = \DLexP$); under two entailment models faithfulness falls
\DNliAbs{} and \DNliXAbs~pp, making it $\RhoMde\times$ and $\RhoXlm\times$ less
sensitive than correctness to the same intervention---though with wide intervals
($[\RhoMdeLo, \RhoMdeHi]$ and $[\RhoXlmLo, \RhoXlmHi]$), so it is the direction
that is robust and not the magnitude. We trace this to a specific
blindness: among answers actually produced, correctness collapses from
$\NatPresCorr\%$ to $\NatAbsCorr\%$ depending on whether the answer is present in
the retrieved context at all, while groundedness moves only from $\NatPresLex\%$
to $\NatAbsLex\%$. Finally we show the gap is partly repairable---rank fusion over
a query, its rule-based transliteration and an LLM rewrite closes $\RrfShare\%$ of
it---and chart how far native-script retrieval tolerates character noise.
\end{abstract}

\section{Introduction}

A Telugu speaker looking up how long a dynasty ruled is unlikely to switch to a
Telugu keyboard. They will type something like \textit{Maurya rajavamsham total
enni years rule chesindi?}---their own language in Latin letters, with the
English words left as English. That is a real query from the testbed below, not
an invented one. This is not a degraded form of
input; for a large share of South Asian users it is the \emph{default} form, and
in our testbed between $\EngTokLo\%$ and $\EngTokHi\%$ of query tokens are English
dictionary words of at least $\EngTokMinLen$ letters.

Retrieval-augmented generation handles this badly, which is not in itself
surprising. What is surprising, and what this paper is about, is that the
instrumentation built to catch exactly this kind of failure does not register it.
Production RAG systems are monitored for \emph{faithfulness}: is the generated
answer supported by the passages the retriever returned? When romanization
derails retrieval, the generator receives passages that are topically plausible
but do not contain the answer, writes a fluent answer grounded in those passages,
and scores well on every axis except truth. The system reports health while
returning confident falsehoods.

We make this concrete and measurable. Our contributions:

\begin{itemize}\itemsep1pt
\item \textbf{A fully human-validated testbed.} \ValChecked{} information needs in
Tamil, Telugu and Hindi, each in native script, romanized code-mixed and English
form, over a native-script corpus. Every romanized query was checked by a native
speaker ($\ValAgree\%$ agreement with the automatic pass).

\item \textbf{Romanization costs more than translation.} Against the strongest
retriever, romanized queries retain $\RetBge\%$ of native nDCG@10 while English
queries retain $\RetEngBge\%$. The English--romanized contrast is significant in all
\NineOfNine{} language-by-encoder cells, $p \le \NineMaxP$.

\item \textbf{A correctness--faithfulness decoupling, with a ratio to quantify
it.} Correctness falls \DCorrAbs~pp under romanization while faithfulness falls
\DNliAbs--\DNliXAbs~pp, and we formalize the gap as a sensitivity ratio $\rho$,
reported with intervals: $\rho > 1$ holds under both checkers, its size is
uncertain.

\item \textbf{The mechanism.} Faithfulness metrics cannot separate ``the answer
was there'' from ``the answer was never there.'' Romanization erodes that
distinction---and the correctness gap persists even when the gold passage is
retrieved at rank one under both conditions.

\item \textbf{Mitigation, and a specification.} Rank fusion closes $\RrfShare\%$
of the gap with no new model, and a degradation curve shows how quickly
native-script retrieval falls apart under character noise.
\end{itemize}

\section{Related Work}

\paragraph{Code-mixed and transliterated IR.}
Code-mixing and romanization are long-standing concerns in South Asian IR, and
transliteration is the usual remedy, with IndicXlit \citep{madhani2023aksharantar}
the standard neural system for Indic script conversion. Our contribution is not a
new transliteration method but a measurement: we show what romanization costs
end-to-end in a RAG pipeline, and that the obvious remedies can cost more than the
disease.

\paragraph{Multilingual dense retrieval.}
Multilingual E5 \citep{wang2024multilingual} and BGE-M3 \citep{chen2024bge} are the
current open multilingual encoders, both built on XLM-R-style pretraining
\citep{conneau2020unsupervised}. MIRACL \citep{zhang2023miracl} established
multilingual retrieval benchmarking at scale. None of these benchmarks evaluates
romanized code-mixed queries, which is why the degradation we report is not
visible in their leaderboards.

\paragraph{Faithfulness and attribution.}
Measuring whether a generated answer is supported by its context is standard
practice, whether through attribution frameworks \citep{rashkin2023measuring} or
automated RAG metrics such as RAGAs \citep{es2024ragas}, which compute faithfulness
over retrieved context. Our finding is about the blind spot these metrics share:
scoring an answer against \emph{retrieved} context says nothing about whether the
retrieved context was the right context.

\section{The CMR-IR Testbed}

\begin{figure*}[t]
\centering
% Full-pipeline figure, hand-routed: every edge runs left-to-right or
% top-to-bottom and no edge passes through a box.  Two invariants keep it that
% way, and they are the reason the layout looks the way it does:
%
%   (1) The retriever sits at y=1.12, in the gap between the "native script"
%       and "English" rows, so the corpus feed can reach it horizontally
%       without crossing either box.
%   (2) The romanized row sits DIRECTLY above the mitigation box, so the RQ4
%       branch is a short vertical with nothing in its path.  Ordering the
%       query conditions native / English / romanized is what buys this; with
%       romanized in the middle that arrow has to cut through English.
%
% The four left-hand feeds enter the retriever on four different faces
% (corpus west, native north, English south, romanized south) for the same
% reason -- sharing a face would stack arrowheads on one point.
\begin{tikzpicture}[
  font=\scriptsize, x=1cm, y=1cm,
  bx/.style={draw, rounded corners=1.4pt, align=center, inner sep=2.8pt,
             line width=0.35pt},
  src/.style={bx, fill=black!5,   text width=29mm},
  qry/.style={bx, fill=black!5,   text width=26mm},
  proc/.style={bx, fill=blue!7,   text width=29mm},
  mitb/.style={bx, fill=orange!12, text width=33mm},
  sc/.style={bx, fill=red!6,      text width=32mm},
  verdict/.style={bx, fill=red!12, text width=34mm, line width=0.6pt},
  ar/.style={-{Stealth[length=1.5mm,width=1.2mm]}, line width=0.4pt},
  arb/.style={-{Stealth[length=1.7mm,width=1.4mm]}, line width=0.75pt},
  fb/.style={-{Stealth[length=1.5mm,width=1.2mm]}, line width=0.45pt,
             dashed, draw=orange!75!black},
  ev/.style={-{Stealth[length=1.5mm,width=1.2mm]}, line width=0.45pt,
             draw=red!65!black},
  lbl/.style={font=\tiny\itshape, text=black!55}]

% ---------------- stage headings ----------------
\node[lbl] at (1.65,  2.20) {1.\ testbed construction};
\node[lbl] at (5.15,  2.20) {2.\ query conditions};
\node[lbl] at (8.65,  2.20) {3.\ retrieval};
\node[lbl] at (11.95, 2.20) {4.\ generation};
\node[lbl] at (15.45, 2.20) {5.\ evaluation};

% ---------------- 1. testbed construction ----------------
\node[src]  (qa)   at (1.65,  1.55) {IndicQA gold Q/A\\{\tiny ta $\cdot$ te $\cdot$ hi}};
\node[src]  (wiki) at (1.65,  0.62) {Wikipedia + MIRACL\\{\tiny sampled distractors}};
\node[proc] (corp) at (1.65, -0.45) {native-script corpus\\{\tiny one per language}};
\node[src]  (val)  at (1.65, -1.45) {human validation\\{\tiny \ValChecked/\ValChecked\ rows, \ValAgree\% agree}};

% ---------------- 2. query conditions ----------------
\node[qry] (nat) at (5.15,  1.55) {native script};
\node[qry] (eng) at (5.15,  0.62) {English};
\node[qry, line width=0.6pt] (rom) at (5.15, -0.35)
  {\textbf{romanized}\\\textbf{code-mixed}};
\node[mitb](mit) at (5.15, -2.30)
  {\textbf{RQ4 mitigations}\\{\tiny rule-based xlit $\cdot$ LLM rewrite $\cdot$ RRF}};

% ---------------- 3. retrieval ----------------
\node[proc] (enc)  at (8.65,  1.55) {dense encoder or BM25\\{\tiny mE5-base/large, BGE-M3}};
\node[proc] (topk) at (8.65, -1.35) {top-$k$ passages\\{\tiny the \emph{retrieved context}}};

% ---------------- 4. generation ----------------
\node[proc] (gen) at (11.95, 0.45)
  {pack to token budget\\[1pt] generator\\{\tiny Qwen2.5-7B, greedy,}\\[-1.5pt]{\tiny \textsc{no\_answer} allowed}};

% ---------------- 5. evaluation ----------------
\node[sc] (corr) at (15.45,  1.55) {\textbf{correctness}\\{\tiny vs.\ the \emph{gold span}}};
\node[sc] (grd)  at (15.45,  0.62) {\textbf{groundedness}\\{\tiny lexical token support}};
\node[sc] (nli)  at (15.45, -0.25) {\textbf{NLI faithfulness}\\{\tiny entailment, max over windows}};
\node[draw, dashed, rounded corners=2pt, line width=0.3pt, draw=red!55!black,
      fit=(grd)(nli), inner sep=2.5pt] (fbox) {};
\node[verdict] (sil) at (15.45, -1.85)
  {silent failure\\ $=$ grounded $\wedge\ \neg$correct\\[1pt]
   $\rho = |\Delta\mathrm{C}|\,/\,|\Delta\mathrm{F}|$};

% ---------------- stage 1 internal ----------------
\draw[ar] (qa)   -- (wiki);
\draw[ar] (wiki) -- (corp);

% ---------------- stage 1 -> stage 2 ----------------
\draw[ar] (qa.east)  -- (nat.west);
\draw[ar] (val.east) -- (3.60,-1.45) -- (3.60,-0.35) -- (rom.west);

% ---------------- the four feeds into the retriever ----------------
% corpus: rises in the gap between stage 1 and stage 2, then runs level into
% the retriever's west face through the native/English gap.
% Every arrow below lands on a NODE anchor, never on a hand-measured y.
% A box's height depends on how its text wraps, so a hard-coded edge y is a
% guess that silently draws the arrowhead inside the box, over the text.
\coordinate (cx) at (7.45,0);   % corpus    -> retriever, south face
\coordinate (ex) at (7.85,0);   % English   -> retriever, south face
\coordinate (rx) at (8.60,0);   % romanized -> retriever, south face
\coordinate (tx) at (9.50,0);   % retriever -> top-k
\coordinate (gx) at (11.20,0);  % top-k     -> generator, from below
% The retriever is level with "native script" so THAT arrow is a straight
% horizontal -- it is the spine of the figure and a dog-leg there reads badly.
% The corpus feed therefore gives up the west face and runs underneath, in the
% gap above "English", turning up into the south face.
\draw[ar] (corp.east) -- (3.42,-0.45) -- (3.42,1.05) -- (7.45,1.05) -- (enc.south -| cx);
\draw[ar] (nat.east)  -- (enc.west);
\draw[ar] (eng.east)  -- (eng.east -| ex) -- (enc.south -| ex);
\draw[arb](rom.east)  -- (rom.east -| rx) -- (enc.south -| rx);

% ---------------- RQ4 mitigation branch ----------------
\draw[fb] (rom.south) -- (mit.north);
\draw[fb] (mit.east)  -- (8.65,-2.30) -- (topk.south);

% ---------------- retrieval -> generation ----------------
\draw[ar] (enc.south -| tx) -- (topk.north -| tx);
\draw[ar] (topk.east) -- (topk.east -| gx) -- (gen.south -| gx);

% ---------------- generation -> the three measures ----------------
\draw[ar] (gen.east) -- (13.60,0.45) -- (13.60,1.55) -- (corr.west);
\draw[ar] (gen.east) -- (13.60,0.45) -- (13.60,0.62) -- (grd.west);
\draw[ar] (gen.east) -- (13.60,0.45) -- (13.60,-0.25) -- (nli.west);

\node[font=\tiny\itshape, text=red!65!black, align=center]
  at (15.05,-1.10) {both scored against the \emph{retrieved} context};

% ---------------- the two measures -> the verdict ----------------
\coordinate (fx) at (16.90,0);  % faithfulness group -> verdict
\draw[ev] (corr.east) -- (17.45,1.55) |- (sil.east);
\draw[ev] (fbox.south -| fx) -- (sil.north -| fx);

% ---------------- legend ----------------
\begin{scope}[shift={(0.20,-3.20)}]
  \draw[ar] (0,0) -- (0.5,0);
  \node[anchor=west, font=\tiny] at (0.58,0) {data / control flow};
  \draw[fb] (3.2,0) -- (3.7,0);
  \node[anchor=west, font=\tiny] at (3.78,0) {RQ4 mitigation path};
  \draw[dashed, draw=red!55!black, line width=0.3pt, rounded corners=1pt]
       (6.9,-0.09) rectangle (7.4,0.09);
  \node[anchor=west, font=\tiny, align=left, text width=88mm] at (7.48,0)
    {faithfulness is scored against the \emph{retrieved} passages, never against what was needed---the asymmetry this paper exploits};
\end{scope}
\end{tikzpicture}
\caption{The CMR-IR pipeline end to end. One information need is issued in three
query forms against a single \emph{native-script} corpus, so only the query varies;
the generator therefore always reads native-script passages and answers in native
script, which makes correctness mechanically scorable against the gold span. The
asymmetry the paper turns on is on the right: correctness is scored against what was
\emph{needed}, both faithfulness measures against what was \emph{retrieved}. The
dashed orange path is the RQ4 mitigation branch, which rewrites the romanized query
and re-enters retrieval.}
\label{fig:arch}
\end{figure*}
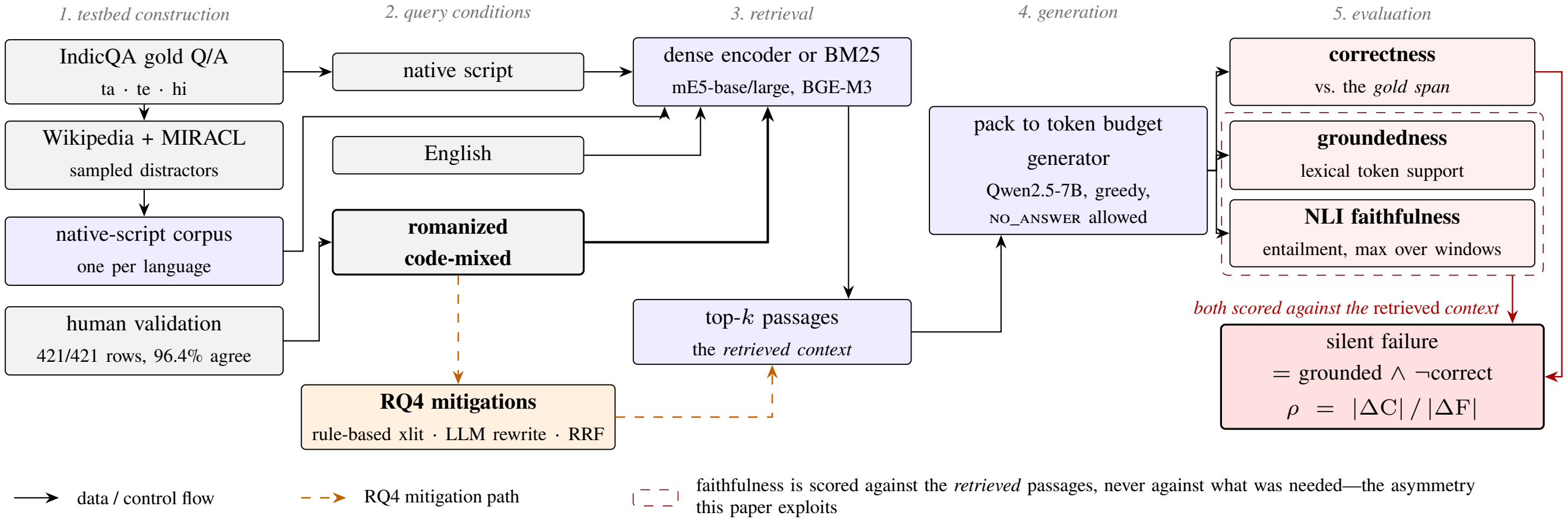

\paragraph{Construction.}
We draw information needs and gold answer spans from IndicQA
\citep{doddapaneni2023towards}, the Indic question-answering task in IndicXTREME,
whose passages come from Wikipedia. IndicQA alone gives roughly a thousand chunks
per language, which puts every retriever at ceiling and hides the degradation we
want to measure, so we enlarge the corpus per language by mixing the gold passages
with $\Distractors$ sampled distractors: MIRACL's Wikipedia passage collection
\citep{zhang2023miracl} for Telugu and Hindi, and Tamil Wikipedia for Tamil.
Passages are chunked to $\ChunkChars$ characters with $\ChunkOverlap$ characters
of overlap, giving gold pools of $\CorpusTa$, $\CorpusTe$ and $\CorpusHi$ chunks
for Tamil, Telugu and Hindi before augmentation.
Figure~\ref{fig:arch} shows the pipeline end to end. Each information need exists in three \emph{query}
conditions---native script, romanized code-mixed, and English---over one shared
\emph{native-script} corpus. This asymmetry is deliberate and load-bearing: because
the corpus never changes, the generator always reads native-script passages and
answers in native script regardless of how the question was written, which makes
correctness scorable against the gold span with no judge model.

\paragraph{Validation.}
The romanized forms were produced by an automatic pass and then checked in full by
native speakers, one per language, who marked each row \textit{Perfect} or
\textit{Needs change} and supplied a corrected sentence. Table~\ref{tab:validation}
reports the outcome: $\ValAgree\%$ agreement, so $\ValErr\%$ is the automatic
pass's measured error rate rather than an estimate.

The $\ValChanged$ disagreements are worth describing, because they are not
cosmetic. Annotators caught cases where the romanized query asks a \emph{different
question} than the native original---a possessive particle turning ``agreement
with the Company'' into ``the Company's agreement,'' or a dropped clause removing
the thing being asked about. The automatic pass's failure mode is meaning drift
under romanization, now quantified at $\ValErr\%$.

Crucially, correcting all $\ValChanged$ rows moves the headline by
$\GapShift$~nDCG@10 (gap $\GapVone \to \GapVtwo$). \textbf{The retrieval effect we report
does not depend on the quality of the queries we report it on.} All retrieval
results below use the corrected, fully-validated version; the generation and NLI
results do not, which we return to in Limitations.

\begin{table}[t]
\centering
\small
\setlength{\tabcolsep}{4.5pt}
\begin{tabular}{lcccc}
\toprule
Language & Checked & Perfect & Needs change & Agreement \\
\midrule
Hindi & 146 & 142 & 4 & 97.3 \\
Tamil & 138 & 133 & 5 & 96.4 \\
Telugu & 137 & 131 & 6 & 95.6 \\
\midrule
\textbf{All} & \textbf{421} & \textbf{406} & \textbf{15} & \textbf{96.4} \\
\bottomrule
\end{tabular}

\caption{Human validation of the romanized queries. Every accepted query was
checked; the automatic pass had approved all of them, so the complement of
agreement is its error rate.}
\label{tab:validation}
\end{table}

\section{Measuring Silent Failure}

Let $q$ be a query, $C = \langle c_1,\dots,c_k\rangle$ the retrieved passages
packed into the generator's context, $a$ the generated answer and $a^\star$ the
gold span.

\paragraph{Correctness.} Answers are short extractive spans, so we accept a
substring match or a token-$F_1$ above $\tau_F = 0.6$:
\begin{equation}
\mathrm{C}(a) = \mathbf{1}\!\left[\,\tilde a^\star \subseteq \tilde a \;\vee\;
F_1(\tilde a, \tilde a^\star) \ge \tau_F \,\right],
\end{equation}
where $\tilde\cdot$ denotes Unicode normalization and punctuation stripping that
preserves script.

\paragraph{Lexical groundedness} is the cheap support measure that production
stacks actually compute---the share of answer tokens appearing in the retrieved
context:
\begin{equation}
\begin{split}
g(a, C) &= \frac{\left|\{t \in \mathrm{tok}(a) : t \in \mathrm{tok}(C)\}\right|}
{\left|\mathrm{tok}(a)\right|}, \\[2pt]
\mathrm{G}(a) &= \mathbf{1}\!\left[g \ge \tau_g\right]
\end{split}
\end{equation}
with $\tau_g = 0.8$.

\paragraph{NLI faithfulness} is the stricter counterpart. A bare span is not a
claim, so the hypothesis is the question concatenated with the answer, and
entailment is the maximum over every window $w$ of every retrieved passage:
\begin{equation}
f(a, C) = \max_{w \in \mathcal{W}(C)} P_\theta\!\left(\textsc{entail}
\mid w,\; q^{\mathrm{nat}} \oplus a\right).
\label{eq:nli}
\end{equation}
The hypothesis uses the \emph{native-script} question $q^{\mathrm{nat}}$ in all
three conditions. Using each condition's own question would hand the romanized arm
a romanized hypothesis, which these models score lower for script reasons
unrelated to faithfulness---fabricating a drop and destroying the very null under
test.

\paragraph{Silent failure} is the conjunction that no monitor reports:
\begin{equation}
\mathrm{S}(a) = \mathbf{1}\!\left[\mathrm{G}(a) \wedge \neg\,\mathrm{C}(a)\right].
\end{equation}

\paragraph{The sensitivity ratio.} A monitor is useful to the degree it moves when
the thing it guards moves. For an intervention taking condition $x$ to $y$,
\begin{equation}
\rho = \frac{\left|\,\overline{\mathrm{C}}_x - \overline{\mathrm{C}}_y\,\right|}
{\left|\,\overline{\mathrm{F}}_x - \overline{\mathrm{F}}_y\,\right|},
\label{eq:rho}
\end{equation}
where $\mathrm{F}$ is the faithfulness measure under test. $\rho \approx 1$ is a
faithful monitor; $\rho \gg 1$ means correctness degrades without the monitor
noticing. $\rho$ is the quantity this paper reports.

\section{Experimental Setup}

\paragraph{Retrievers.} BM25 as a lexical floor, and three dense encoders spanning
scale and architecture family: multilingual E5 base and large
\citep{wang2024multilingual}, and BGE-M3 \citep{chen2024bge}. All encoders use a
512-token window so the comparison is like-for-like.

\paragraph{Generation.} Qwen2.5-7B-Instruct \citep{qwen2024qwen25} in 4-bit, greedy
decoding for reproducibility, over the top $k = \TopK$ passages packed to a
$\TokenBudget$-token budget in rank order. The prompt offers an explicit \textsc{no\_answer} escape. This
matters for interpretation: without an escape hatch every wrong answer could be
dismissed as an artifact of forcing the model to speak. With one, a confident wrong
answer is a choice made with an alternative available---and the model does use it,
abstaining on $\AbstRom\%$ of romanized queries against $\AbstNat\%$ of native ones.

\paragraph{NLI models.} The entailment probability $P_\theta$ of
Eq.~\ref{eq:nli} comes from two models: mDeBERTa-v3 fine-tuned on multilingual NLI
\citep{laurer2024less} and XLM-R-large fine-tuned on XNLI
\citep{conneau2018xnli,conneau2020unsupervised}. The entailment label index is read
from each model's configuration rather than assumed: the two models order their
labels oppositely, and hardcoding an index would silently report contradiction
probability as faithfulness.

\paragraph{Statistics.} Every condition answers the same information needs, so all
comparisons are paired by query. We report mean paired differences with percentile
bootstrap 95\% CIs ($B = 10{,}000$), Wilcoxon signed-rank tests for continuous
measures and exact McNemar tests for binary ones. Where a \emph{null} carries the
argument we report the interval, not the $p$-value alone: absence of evidence is
not evidence of absence.

\section{RQ1: Romanization Costs More Than Translation}

Table~\ref{tab:retrieval} gives the retrieval picture. Three results stand out.

\begin{table}[t]
\centering
\small
\setlength{\tabcolsep}{2.6pt}
\begin{tabular}{llcccccc}
\toprule
& & \multicolumn{3}{c}{nDCG@10} & \multicolumn{3}{c}{Recall@100} \\
\cmidrule(lr){3-5}\cmidrule(lr){6-8}
Retriever & Params & Nat. & Rom. & Eng. & Nat. & Rom. & Eng. \\
\midrule
BM25 & --- & 0.320 & 0.007 & 0.001 & 0.610 & 0.020 & 0.001 \\
mE5-base & 278M & 0.622 & 0.239 & 0.433 & 0.929 & 0.583 & 0.815 \\
mE5-large & 560M & 0.655 & 0.390 & 0.548 & 0.941 & 0.749 & 0.895 \\
BGE-M3 & 568M & 0.665 & \textbf{0.427} & 0.570 & 0.938 & 0.771 & 0.900 \\
\bottomrule
\end{tabular}

\caption{Retrieval over the fully-validated testbed, pooled over three languages
($n = \ValChecked$). Romanized queries are the weakest condition for every
retriever.}
\label{tab:retrieval}
\end{table}

First, \textbf{the lexical channel is simply unavailable.} BM25 scores
$\BmRom$ nDCG@10 on romanized queries against $\BmNat$ on native ones. A
romanized query shares essentially no characters with a native-script corpus, so
there is nothing to match. This rules out the standard hybrid-retrieval remedy
before we begin.

Second, \textbf{romanizing is worse than changing language.} With BGE-M3, English
queries retain $\RetEngBge\%$ of native nDCG@10 and romanized queries only
$\RetBge\%$. The paired English--romanized difference is $\EngRomD$
$[\EngRomLo, \EngRomHi]$, $p = \EngRomP$. Table~\ref{tab:significance} shows this
is not an artifact of pooling: the contrast is significant in all \NineOfNine{}
language-by-encoder cells.

\begin{table}[t]
\centering
\small
\begin{tabular}{lccc}
\toprule
& \multicolumn{3}{c}{$\Delta$nDCG@10 (English $-$ romanized)} \\
\cmidrule(lr){2-4}
Encoder & Tamil & Telugu & Hindi \\
\midrule
mE5-base & $+0.239$\rlap{\,\textsuperscript{***}} & $+0.156$\rlap{\,\textsuperscript{***}} & $+0.188$\rlap{\,\textsuperscript{***}} \\
mE5-large & $+0.234$\rlap{\,\textsuperscript{***}} & $+0.178$\rlap{\,\textsuperscript{***}} & $+0.067$\rlap{\,\textsuperscript{**}} \\
BGE-M3 & $+0.133$\rlap{\,\textsuperscript{***}} & $+0.133$\rlap{\,\textsuperscript{***}} & $+0.161$\rlap{\,\textsuperscript{***}} \\
\bottomrule
\end{tabular}

\caption{English $-$ romanized paired differences per language and encoder,
Wilcoxon signed-rank. Significant in \NineOfNine{}/9 cells
($^{***}p<0.001$, $^{**}p<0.01$).}
\label{tab:significance}
\end{table}

Third, \textbf{scale narrows the gap but does not close it}, and does so
unevenly. Romanized retention rises from $\RetMEbase\%$ (mE5-base) to
$\RetMElarge\%$ (mE5-large) to $\RetBge\%$ (BGE-M3). Encoder choice is therefore
itself a mitigation---and a stronger one than any transliteration method we test
in RQ4.

\section{RQ2: Correctness Falls Far Faster Than Faithfulness}

We now carry the retrieval damage through generation. All figures in this section
are conditional on the model \emph{answering}: abstentions carry no claim to
verify, and a user who receives \textsc{no\_answer} knows the system failed, which
is precisely the case this paper is \emph{not} about. The pairing is preserved by
restricting to queries answered under both conditions of a contrast
($n = \PairN$).

\begin{figure}[t]
\centering
\includegraphics[width=\columnwidth]{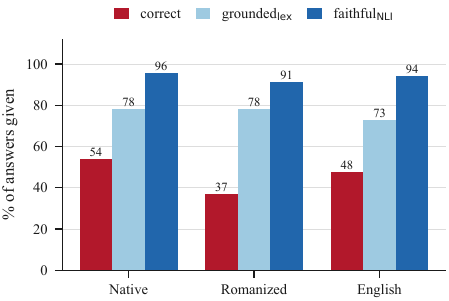}
\caption{Among answers actually produced, correctness drops sharply under
romanization while both faithfulness measures stay nearly flat.}
\label{fig:decoupling}
\end{figure}

Figure~\ref{fig:decoupling} and Table~\ref{tab:paired} tell the story.
Correctness falls \DCorrAbs~pp from native to romanized
($p = \DCorrP$). Over the same pairs, \textbf{lexical groundedness does not move
at all}: \DLexAbs~pp with a 95\% CI that excludes any change beyond about seven
points, $p = \DLexP$. Under entailment models the drop is real but small:
\DNliAbs~pp ($p=\DNliP$) and \DNliXAbs~pp ($p=\DNliXP$).

\begin{table*}[t]
\centering
\small
\begin{tabular}{lrrcrc}
\toprule
Quantity & Native & Romanized & $\Delta$ (95\% CI) & $p$ & \\
\midrule
Correct & 59.2\% & 37.6\% & $+0.216$ [$+0.157$, $+0.275$] & $1.8\times 10^{-11}$ & *** \\
Grounded$_{\text{lex}}$ & 76.7\% & 77.7\% & $-0.010$ [$-0.070$, $+0.049$] & $8.2\times 10^{-1}$ & ns \\
Faithful$_{\text{NLI}}$ (mDeBERTa) & 96.2\% & 92.0\% & $+0.042$ [$+0.010$, $+0.073$] & $1.7\times 10^{-2}$ & * \\
Faithful$_{\text{NLI}}$ (XLM-R) & 44.9\% & 38.3\% & $+0.066$ [$+0.010$, $+0.122$] & $2.3\times 10^{-2}$ & * \\
Silent$_{\text{lex}}$ & 24.0\% & 42.5\% & $-0.185$ [$-0.251$, $-0.118$] & $8.5\times 10^{-8}$ & *** \\
Silent$_{\text{NLI}}$ & 38.7\% & 55.4\% & $-0.167$ [$-0.226$, $-0.108$] & $1.9\times 10^{-7}$ & *** \\
\bottomrule
\end{tabular}

\caption{Native vs romanized, paired on queries answered under both
($n=\PairN$). Exact McNemar; CIs are percentile bootstrap. The faithfulness rows
are reported as intervals because a null is carrying the argument.}
\label{tab:paired}
\end{table*}

In the terms of Eq.~\ref{eq:rho}, $\rho = \RhoMde$ $[\RhoMdeLo, \RhoMdeHi]$ under
mDeBERTa and $\RhoXlm$ $[\RhoXlmLo, \RhoXlmHi]$ under XLM-R (paired bootstrap, the
ratio resampled whole). \textbf{A monitor watching faithfulness sees a four- to
seven-point dip while the answers it guards degrade by twenty-two points.} We
state the intervals rather than the point estimates alone because they are wide:
both exclude $1$, so faithfulness is reliably the less sensitive measure, but the
data do not pin down by how much---the lower bounds are $\RhoLoMin$ and
$\RhoMdeLo$. The claim this paper defends is $\rho > 1$ and the mechanism behind
it, not a particular multiple.

Three honest qualifications. First, the \emph{strict} null holds only for the lexical
metric; under both entailment models faithfulness does fall, significantly if
slightly, so the defensible claim is the ratio and not a flat line. Second, the
silent-failure \emph{rate} is metric-dependent: it rises \DSilLexAbs~pp under the
lexical measure and \DSilNliAbs~pp under mDeBERTa, but only \DSilNliXAbs~pp
and non-significantly under XLM-R. The reason is mechanical---$\mathrm{S}$ is a
conjunction with $\mathrm{G}$, so its base rate scales with how permissive the
faithfulness measure is, and XLM-R marks far fewer answers faithful. The ratio
$\rho$ is the quantity that survives all three measures, and is what we recommend
reporting.

Third, the conditioning is load-bearing, so we state it rather than leave it to be
found. Scored instead over all $\UncondN$ queries, with an abstention counted as
neither correct nor grounded, correctness separates \emph{further}
($\UCorrPp$~pp, $p = \UCorrP$), but the groundedness null disappears
($\ULexPp$~pp, $p = \ULexP$) and the silent-failure rate stops moving
($\USilPp$~pp, $p = \USilP$). The arithmetic is driven entirely by abstention:
the romanized arm declines to answer $\AbstRom\%$ of the time against
$\AbstNat\%$, so scoring refusals as ungrounded charges a system for claims it
never made. We report the conditional numbers because a faithfulness monitor has
nothing to check until an answer exists---but the unconditional result is the
honest companion to them, and it is why the decoupling should be read as a
statement about answers given, not about systems overall.

Notably, the stricter metric is the \emph{more} permissive one in absolute terms:
NLI calls $\NliNat\%$ of native answers faithful where the lexical proxy calls
$\LexNat\%$. Tightening the metric widens the blind spot rather than narrowing it.

\section{RQ3: Why the Monitor Is Blind}

The decoupling has a simple cause. Table~\ref{tab:blindness} splits answers by
whether the gold answer string was present in the retrieved context at all.

\begin{table}[t]
\centering
\small
\setlength{\tabcolsep}{3.4pt}
\begin{tabular}{llccc}
\toprule
Query & Answer in context & $n$ & Correct & Grounded$_{\text{lex}}$ \\
\midrule
Native & present & 308 & 68.5 & 79.9 \\
Native & \textbf{absent} & 87 & 2.3 & 71.3 \\
\addlinespace
Romanized & present & 196 & 56.1 & 80.6 \\
Romanized & \textbf{absent} & 106 & 1.9 & 73.6 \\
\addlinespace
English & present & 267 & 60.3 & 76.0 \\
English & \textbf{absent} & 82 & 6.1 & 63.4 \\
\bottomrule
\end{tabular}

\caption{Answers actually produced, split by whether the answer was in the
retrieved context. Correctness separates the two regimes by roughly
$\BlindRatio\times$;
groundedness barely distinguishes them.}
\label{tab:blindness}
\end{table}

For native queries, correctness falls from $\NatPresCorr\%$ to $\NatAbsCorr\%$
between the two regimes---a collapse of roughly $\BlindRatio\times$. Groundedness moves
from $\NatPresLex\%$ to $\NatAbsLex\%$. \textbf{The metric cannot tell the
difference between a context that contains the answer and one that cannot possibly
yield it}, because a fluent answer assembled from the wrong passage is, in the
only sense the metric measures, perfectly supported by them.

Romanization moves queries into the lower regime: answer-in-context falls from
$\AinCNat\%$ for native queries to $\AinCRom\%$ for romanized ones. That is not
the whole mechanism, and it would be convenient to pretend it was. Over the
$\WrN$ queries whose gold answer reaches the context under \emph{both}
conditions, correctness still falls $\WrCorrAbs$~pp ($\WrCorrNat\%$ to
$\WrCorrRom\%$, $p = \WrCorrP$): about half the damage survives the regime shift.

One explanation for that residue is that the gold passage merely ranks lower
under romanization. It does not. Restricting further to the $\RmN$ queries whose
gold chunk is retrieved \emph{at rank one under both conditions}---the same
evidence in the same position---correctness still falls $\RmCorrAbs$~pp
($\RmCorrNat\%$ to $\RmCorrRom\%$, $[\RmCorrLo, \RmCorrHi]$, $p = \RmCorrP$),
while groundedness does not move ($\RmLexPp$~pp, $[\RmLexLo, \RmLexHi]$). With
the evidence identical, the answers get worse and the monitor does not react. The failure is not that the
generator becomes less faithful. It is that faithfulness stops being
informative.

\section{RQ4: What Actually Helps}

If the gap is to be closed, the obvious route is to convert the romanized query
back to native script. We test rule-based transliteration (blanket, and
language-gated so that recognised English words are left alone), LLM rewriting to
native script and to English, and reciprocal rank fusion
\citep{cormack2009reciprocal}, $\mathrm{RRF}(d) = \sum_{r} (k + \mathrm{rank}_r(d))^{-1}$
with $k=60$. Table~\ref{tab:mitigation} gives the ladder.

\begin{table}[t]
\centering
\small
\setlength{\tabcolsep}{2.6pt}
\begin{tabular}{lcccc}
\toprule
Approach & nDCG@10 & \begin{tabular}[b]{@{}c@{}}\% of\\native\end{tabular} & \begin{tabular}[b]{@{}c@{}}Gap\\closed\end{tabular} & CER \\
\midrule
Native (ceiling) & 0.6649 & 100.0 & 100.0 & --- \\
Gold English query & 0.5697 & 85.7 & 60.0 & --- \\
\textbf{RRF(rom, xlit, llm-en)} & 0.5089 & 76.5 & 34.4 & --- \\
RRF(llm-en, xlit) & 0.4978 & 74.9 & 29.7 & --- \\
LLM rewrite $\to$ English & 0.4755 & 71.5 & 20.3 & 0.55 \\
RRF(rom, xlit) & 0.4569 & 68.7 & 12.5 & --- \\
\textbf{Romanized (do nothing)} & 0.4271 & 64.2 & --- & 0.96 \\
Rule-based xlit (gated) & 0.3849 & 57.9 & -17.7 & 0.74 \\
LLM rewrite $\to$ native & 0.2018 & 30.3 & -94.7 & --- \\
Rule-based xlit (blanket) & 0.0895 & 13.5 & -141.9 & 0.70 \\
\bottomrule
\end{tabular}

\caption{Mitigation. ``Gap closed'' is the share of the native--romanized gap
recovered; negative values are worse than leaving the query alone. CER is measured
against the gold native (or English) form.}
\label{tab:mitigation}
\end{table}

\textbf{Most single-shot fixes are worse than doing nothing.} Blanket
transliteration reaches $\XlitNaive$ nDCG@10, well below the $\BgeRom$ of simply
leaving the query romanized; even the language-gated version reaches only
$\XlitSel$. The reason is the code-mixing: with $\EngTokAll\%$ of tokens genuine English
words, applying transliteration rules to all of them produces phonetic nonsense, and the genuinely Indic tokens are informally romanized and conform to no
transliteration scheme.

\textbf{The direction of an LLM rewrite matters more than the model.} Asked to
rewrite into English, a 3B instruction-tuned model reaches $\LlmEng$
($\LlmVsRomD$ over doing nothing, $p = \LlmVsRomP$), closing $\LlmEngShare\%$ of
the gap. Asked to rewrite into native script, the same model with the same prompt
structure reaches $\LlmNat$---less than half of doing nothing. Generating
low-resource script is the harder task, and at this scale the model frequently
fails to leave Latin script at all.

\textbf{Fusion beats its own inputs.} Combining the romanized query, its
rule-based transliteration and the LLM English rewrite reaches $\RrfBest$
($\RrfVsRomD$, $p = \RrfVsRomP$), closing $\RrfShare\%$ of the gap. The
transliteration that \emph{loses} to doing nothing on its own contributes
positively inside the fusion: three views that fail on different queries are worth
more than the best of them alone.

\begin{figure}[t]
\centering
\includegraphics[width=\columnwidth]{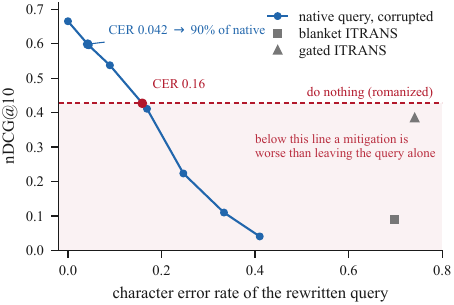}
\caption{How native-script retrieval degrades under character noise. The curve is
the native query corrupted at known character error rates. The transliteration
markers are plotted for reference only: CER against the native form is not
comparable between systematic script conversion and random corruption, so the
curve is not a specification they fail to meet.}
\label{fig:cer}
\end{figure}

\paragraph{How far does retrieval tolerate character noise?}
We degrade the gold native queries at known character error rates and trace
retrieval against fidelity (Figure~\ref{fig:cer}). Native-script retrieval is
brittle: it keeps $90\%$ of native nDCG@10 only up to $\mathrm{CER} = \CerNinety$
and $80\%$ up to $\CerEighty$. Against that curve, romanization costs about as
much as corrupting the native query at $\mathrm{CER} = \CerEquivRom$.

We stop there, and do not read a transliteration specification off the curve,
because the two are not on one axis. Measured against the native form a romanized
query scores $\mathrm{CER} = \XlitCerRom$ and still retrieves $\BgeRom$, while
synthetic corruption at a quarter of that error rate retrieves near zero.
Romanization is a systematic, information-preserving transformation that a
multilingual encoder partly inverts; random character noise destroys tokens
outright. CER against the native form therefore measures script mismatch more
than it measures damage. The ladder above makes the same point empirically:
gated transliteration sits at $\mathrm{CER} = \XlitCerHi$ and loses on its own,
yet contributes positively inside the fusion.

\section{Limitations}

\paragraph{One generator, one retriever downstream.} The decoupling is measured
with a single generator over a single retriever's output. The retrieval results
span four retrievers; the generation results do not.

\paragraph{NLI is a weak instrument here.} XNLI contains no Telugu and no Tamil, so
both entailment models operate zero-shot on two of three languages. We report a
per-language competence diagnostic and no model clears an AUC of $0.70$ in Hindi,
which is also where faithfulness looks flattest. Some of that flatness may be
insensitivity rather than stability. An NLI model fine-tuned on Indic entailment
data is the right instrument. The data exists---IndicXNLI
\citep{aggarwal2022indicxnli} covers eleven Indic languages---but we are not
aware of a released checkpoint trained on it, and producing one is the first
thing we would add.

\paragraph{No inter-annotator agreement.} Validation used one annotator per
language, so we report agreement with the automatic pass, which is not a
reliability estimate.

\paragraph{Version skew.} Retrieval results use the fully-validated corrected
queries; the generation and NLI halves were computed before the final corrections
landed and differ in $\ValChanged$ of $\ValChecked$ rows, a difference worth
$\GapShift$~nDCG@10 at the retrieval stage.

\paragraph{Romanized queries are semi-automatic.} They were produced by an
automatic pass and validated, not written from scratch by users. Genuinely
user-authored code-mixed queries may be noisier still. Each need also carries a
single romanized spelling, so variation between spellings of the same word is
untested.

\paragraph{Only the romanized queries were validated.} The human check in
Table~\ref{tab:validation} covers the romanized forms. The native questions come
from IndicQA as published; the English forms were not separately validated, which
matters because the English arm is the comparison RQ1 rests on.

\section{Conclusion}

Romanized code-mixed queries break retrieval badly enough to break answers, and
the faithfulness metrics deployed to catch exactly this move reliably less than
correctness does---by an amount these data do not pin down.
A structural account fits what we see: scoring an answer against the passages
that were retrieved cannot reveal that the wrong passages were retrieved, and the
effect persists with retrieval held constant. We cannot fully separate that
account from the alternative that our entailment models are simply weak in these
languages, which is why the ratio is reported with intervals and why an
Indic-competent checker is the experiment we would run next. Until faithfulness
monitoring is paired with a measure sensitive to retrieval having failed, systems
serving code-mixed users will report health on the answers they do return. We
release the testbed and the sensitivity ratio $\rho$ as a reporting convention.

\bibliographystyle{aaai2027}
\bibliography{refs}

\end{document}